\documentclass[runningheads]{llncs}
\usepackage{graphicx}
\usepackage{amsmath}
\usepackage{amssymb}
\begin{document}
\title{DCSTD: Degradation-Conditioned Scale-Transition Distillation for Remote Sensing Image Dehazing}
%
%
\author{Zitong Wang\inst{1}\orcidID{0009-0005-9991-069X} \and
Jiahui Li\inst{2}\orcidID{0009-0009-8244-3094} \and
Xiulai Li\inst{1}\orcidID{0000-0001-7867-2032} \and
Chengchao Wang\inst{1}\orcidID{0009-0009-8619-3248}} 
\authorrunning{Zitong Wang et al.}
\titlerunning{DCSTD for Remote Sensing Image Dehazing}
%
\institute{Hainan University, Haikou 570228, China \and
Hainan Vocational University of Science and Technology, Haikou 571126, China
\email{lixiulai01@hainanu.edu.cn, wangchengchao@hainanu.edu.cn}\\}
\maketitle              
\begin{abstract}
Remote sensing images acquired under hazy atmospheric conditions often exhibit reduced contrast, color distortion, and weakened spatial details. Compact dehazing networks are attractive for deployment, but their reduced capacity can limit the preservation of structural information. This paper presents Degradation-Conditioned Scale-Transition Distillation (DCSTD), a teacher--student framework for remote sensing image dehazing. A Res2Net-based teacher guides a lightweight encoder-decoder student through normalized transitions between adjacent feature scales. Specifically, each feature tensor is converted into a channel-aggregated activation-energy map, spatially standardized, and differenced from the upsampled map at the adjacent coarser scale. To improve robustness to varying haze strengths, a stochastic atmospheric-scattering-inspired generator creates multiple degraded views from the same clear training image, and a cross-view consistency objective regularizes the student's scale-transition descriptors. The student is jointly optimized using paired reconstruction, cross-scale transition distillation, and multi-degradation consistency losses. Experimental results on both DHID and LHID demonstrate encouraging performance.
\end{abstract}

\section{Introduction}

Optical remote sensing images support land-cover interpretation, environmental monitoring, agricultural assessment, and disaster analysis. Atmospheric particles and water droplets scatter and attenuate reflected light, reducing contrast and obscuring spatial details. Because haze density can vary within a scene, local boundaries, small objects, and textures may be degraded unevenly. Remote sensing image dehazing therefore needs to restore visibility while preserving scene structures \cite{AFAM2026}.

Existing research on remote sensing image dehazing can be discussed from three perspectives: physics-based and prior-guided methods, data-driven methods, and knowledge transfer or degradation-aware representation learning. These directions address haze formation, image reconstruction, and feature representation, respectively \cite{BINV2026}.

Despite their progress, two issues remain in compact teacher--student restoration. First, teacher and student networks may have different feature-channel dimensions, making direct channel-wise matching difficult without feature alignment. Second, paired training images represent limited haze conditions, whereas test images may contain different haze strengths. These issues motivate a channel-independent transfer representation and a consistency objective across multiple degradation views of the same scene. The importance of model efficiency and limited annotated remote-sensing data has also been discussed in previous work \cite{yang2024dvkt,liu2021review,zhou2026review}.

To address these issues, we propose Degradation-Conditioned Scale-Transition Distillation (DCSTD), a teacher--student framework for remote sensing image dehazing. DCSTD converts feature tensors into channel-aggregated activation-energy maps and transfers normalized transitions between adjacent feature scales from a frozen teacher to a lightweight student. It also uses a stochastic atmospheric-scattering-inspired process to generate multiple haze views from each clear training image and applies a multi-degradation consistency objective to the student's scale-transition descriptors. The student is trained with paired reconstruction, cross-scale transition distillation (CST), and multi-degradation structural consistency (MDSC); only the student is retained for inference. The contributions are summarized as follows:
\begin{itemize}
    \item We introduce a channel-aggregated scale-transition representation that transfers normalized activation-energy changes without requiring channel-wise correspondence between teacher and student networks.
    \item We formulate a same-scene multi-degradation consistency objective to regularize student scale-transition descriptors across synthetic haze views generated from the same clear image.
    \item We develop a training--inference separated framework combining paired reconstruction, CST, and MDSC, while removing the teacher and auxiliary distillation operations at inference.
\end{itemize}

\section{Related Work}\label{sec:related_work}

\subsection{Physics-based and Prior-guided Methods}

\textbf{Traditional Prior-based Methods.}
Traditional dehazing methods use the atmospheric scattering model and handcrafted priors to estimate atmospheric light and transmission. He et al. \cite{he2009dark} introduced the dark channel prior (DCP), based on the observation that most local patches in haze-free outdoor images contain very low-intensity pixels in at least one color channel. Combined with the scattering model, DCP enables transmission estimation and haze removal. For optical satellite images, Huang et al. \cite{huang2019progressive} proposed progressive transmission estimation based on dark-channel statistics and a maximum-transmission constraint. Guided filtering refines the transmission, which is re-estimated from the initial restored image and further adjusted by power-law stretching using manually selected samples. Manually selected samples determine the optimal stretched transmission to preserve fidelity in hazy regions. Although these methods are physically interpretable, their performance depends on prior reliability and atmospheric estimation, which can be affected by complex scenes and non-uniform haze.

\textbf{Prior-guided Learning Methods.}
Recent methods integrate physical priors into deep networks. Li et al. \cite{li2023gtmnet} proposed GTMNet, combining CNNs and vision Transformers with a dark-channel-derived guided transmission map. A spatial feature transform (SFT) layer injects transmission information into network features, while a strengthen-operate-subtract (SOS) module refines local features. The SFT position and SOS input are configured to determine the final network structure. Wei et al. \cite{wei2023selfsupervised} proposed a zero-shot self-supervised remote sensing dehazing network. DCP first estimates atmospheric light, transmission, and an initial restored image; two RefineNets then refine the transmission and image. A re-degradation process enforces consistency between the regenerated and input hazy images. During inference, the model is optimized in a zero-shot manner for each input image. These methods combine physical priors with learnable refinement, but remain dependent on prior estimation and refinement quality.

\subsection{Data-driven Image Dehazing Methods}

\textbf{SAR-guided Multi-sensor Fusion Methods.}
Huang et al. \cite{huang2020satehaze} established SateHaze1k, containing 1,200 groups of SAR images, hazy RGB images, and corresponding clear ground-truth images under thin, moderate, and thick haze. They proposed an end-to-end conditional generative adversarial network (cGAN) for optical satellite image dehazing. Its generator combines an RGB encoder--decoder with a SAR information highway; the two feature streams are added to restore the optical image. Dilated residual blocks and skip connections are used to aggregate contextual information and fuse features across levels.

\textbf{Remote Sensing Image Dehazing Networks.}
Zhang and Wang \cite{zhang2022dense} proposed dynamic collaborative inference learning (DCIL) for dense-haze restoration. It combines dynamic mutual enhancement of texture and semantic features, spectrum-aware aggregation of multi-scale results, a Siamese collaborative criterion, and phased learning with gradually increasing haze concentration. Song et al. \cite{song2023rsdformer} developed RSDformer, integrating detail-compensated transposed attention, a dual-frequency adaptive block, and dynamic gated feature fusion to capture local and non-local dependencies and exchange multi-scale features. Dong et al. \cite{dong2024eded} proposed EDED-Net, which uses multi-scale and stepped-attention detail enhancement units to recover image details under non-uniform haze. The attention unit processes haze-related and high-frequency information at deep, middle, and shallow levels, together with a parallel normalization module. Its experiments on SateHaze1k and HRSD evaluate performance across different haze levels and remote sensing scenes. Kulkarni et al. \cite{kulkarni2024c2air} introduced C$^2$AIR, combining density-aware query modulation, cross-collaborative feed-forward processing, and gated adaptive feature fusion for aerial images with different haze densities. These methods exploit multi-scale features, attention, frequency information, or auxiliary sensors to address different aspects of remote sensing restoration. However, variations in haze density and scene characteristics remain challenging.

\subsection{Knowledge Transfer and Degradation-aware Representation Learning}

\textbf{Teacher--Student Knowledge Transfer.}
Knowledge distillation transfers information from a large teacher or ensemble to a smaller student. Hinton et al. \cite{hinton2015distilling} introduced a general framework for compressing model knowledge into a deployable network. For remote sensing image dehazing, Yang et al. \cite{yang2024dvkt} proposed Dual-View Knowledge Transfer (DVKT), with intra-layer transfer of teacher features and inter-layer transfer of cross-layer correlations. These modules guide hierarchical student representations and improve lightweight restoration. However, transferring intermediate features between networks with different channel dimensions or structures may require additional alignment.

\textbf{Contrastive and Degradation-aware Representation Learning.}
Contrastive and consistency objectives provide constraints beyond pixel-level reconstruction. Zheng et al. \cite{zheng2023c2pnet} proposed C$^2$PNet, using the hazy input and outputs from existing dehazing methods as negative samples, curricular reweighting, and a physics-aware dual-branch unit. Wang et al. \cite{wang2024ucl} proposed UCL-Dehaze for real-world dehazing with unpaired clear and hazy images. Its self-contrastive perceptual loss brings restored images closer to clear samples and separates them from hazy samples, while adversarial training aligns their distributions. These methods exploit sample relationships or unpaired data, rather than explicitly transferring normalized feature transitions across adjacent scales under multiple degradation conditions.

Inspired by the above studies, we propose DCSTD, which transfers channel-aggregated activation-energy maps and their normalized transitions between adjacent feature scales. Furthermore, we regularize these descriptors across synthetic haze views of the same scene, thereby combining hierarchical teacher--student transfer with same-scene degradation consistency.

\section{Proposed Method}

\subsection{Overall Framework}

Let $J$ denote a clear remote sensing image and $I_0$ its paired hazy observation. DCSTD contains a teacher network $T_{\phi}$, a lightweight student network $S_{\theta}$, a synthetic-view generator, and two training-time distillation objectives. A pretrained teacher checkpoint is loaded, and the teacher parameters are frozen during student training. For each input view, both networks produce a restored image and five decoder feature maps at progressively finer spatial resolutions: $1/16$, $1/8$, $1/4$, $1/2$, and $1\times$. The student is optimized using paired reconstruction, CST, and MDSC losses. The teacher, synthetic-view generator, and distillation objectives are not required during inference.

\begin{figure}[t]
\centering
\includegraphics[width=0.98\textwidth]{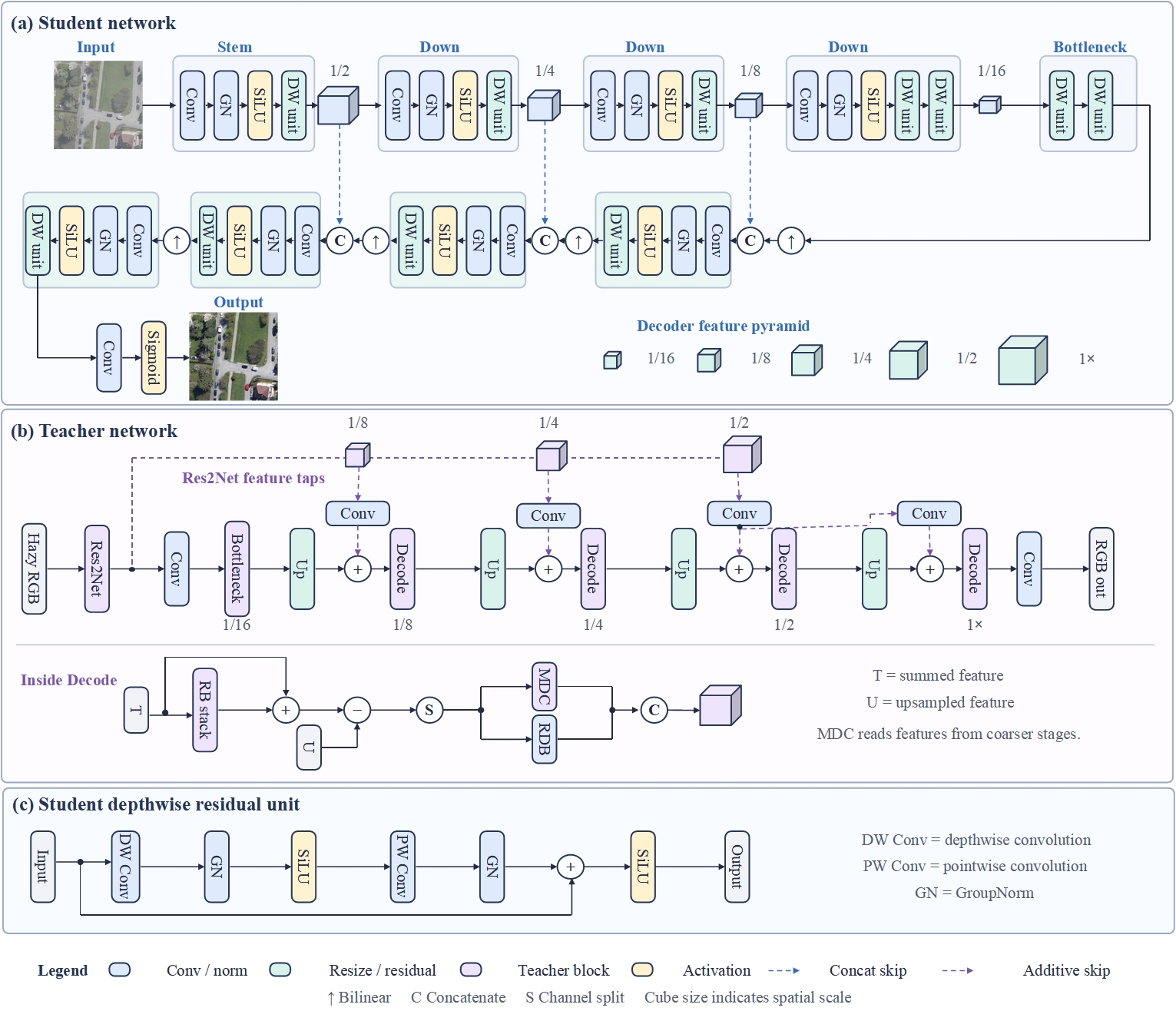}
\caption{Network architectures used in DCSTD. (a) Lightweight student network. (b) Teacher network with a Res2Net-based encoder and multi-scale decoder. (c) Student depthwise residual unit. The distillation objectives are applied during training and are not part of the inference network.}
\label{fig:architecture}
\end{figure}

Figure~\ref{fig:architecture} shows the network architectures used in DCSTD. Panel (a) presents the student encoder--decoder, panel (b) presents the teacher network, and panel (c) details the student depthwise residual unit. CST and MDSC are training objectives rather than additional convolutional blocks in the deployed student.

For an input view $I_v$, the student produces
\begin{equation}
    \left(\hat{J}_v^S,\{F_{S,v}^{l}\}_{l=1}^{L}\right)
    = S_{\theta}(I_v),
\end{equation}
while the frozen teacher produces
\begin{equation}
    \left(\hat{J}_v^T,\{F_{T,v}^{l}\}_{l=1}^{L}\right)
    = T_{\phi}(I_v),
\end{equation}
where $L=5$ and the feature lists are ordered from coarse to fine. The teacher restoration output is not used as a direct image-level distillation target; its intermediate features provide the CST supervision.

\subsection{Lightweight Student and Teacher Networks}

\textbf{Student network.} The student is an encoder--decoder network designed to reduce the computational cost of the teacher. It begins with a convolutional stem that downsamples the input to half resolution and applies a depthwise residual unit. Three further downsampling stages produce feature maps at $1/4$, $1/8$, and $1/16$ resolution. With the default base width $b=24$, the channel widths of these stages are $b$, $2b$, $3b$, and $4b$, respectively. The bottleneck contains two depthwise residual units. The decoder progressively upsamples the bottleneck representation, concatenates it with the corresponding encoder feature, and applies convolutional and depthwise residual refinement. A final full-resolution refinement stage and a sigmoid RGB head produce the restored image in the range $[0,1]$. The student returns five feature maps in coarse-to-fine order for CST and MDSC.

Each student depthwise residual unit first applies a $3\times3$ depthwise convolution, Group Normalization, and a SiLU activation. A $1\times1$ pointwise convolution and Group Normalization then transform the feature channels. The transformed feature is added to the input through a residual connection and passed through a SiLU activation. The use of depthwise-separable convolution follows an efficiency-oriented design also used in lightweight architectures such as MobileNetV2; the student here is a task-specific encoder--decoder rather than a direct implementation of MobileNetV2 \cite{sandler2018mobilenetv2}.

\textbf{Teacher network.} The teacher adopts a Res2Net-based encoder with a multi-scale bottleneck design \cite{gao2021res2net}. Its encoder features are projected to the decoder channel dimensions. Starting from the $1/16$ representation, the decoder progressively upsamples the features and refines them at the $1/8$, $1/4$, $1/2$, and full-resolution stages. Residual units, residual-dense fusion blocks, and iterative multi-scale decoder-fusion blocks are used in these stages. The teacher returns five decoder features, ordered from coarse to fine, together with an RGB restoration output. During student training, the loaded teacher checkpoint is kept frozen, and its intermediate features provide the CST targets.

\subsection{Cross-Scale Transition Distillation}

The teacher and student have different channel dimensions, which makes direct channel-wise feature matching unsuitable. DCSTD therefore converts each feature tensor into a channel-aggregated activation-energy map. For a feature tensor $F_m^l\in\mathbb{R}^{C_m^l\times H_l\times W_l}$, where $m\in\{S,T\}$ denotes the student or teacher, the activation-energy map is defined as
\begin{equation}
    E_m^l(x,y)
    =
    \sqrt{
    \frac{1}{C_m^l}
    \sum_{c=1}^{C_m^l}
    \left(F_m^l(c,x,y)\right)^2+\epsilon
    }.
\end{equation}
This operation aggregates channel responses into a one-channel spatial representation and removes the requirement for a one-to-one correspondence between teacher and student channels.

The activation-energy map is standardized independently for each image and feature level:
\begin{equation}
    Z_m^l
    =
    \frac{E_m^l-\mu(E_m^l)}
    {\max\{\sigma(E_m^l),\epsilon\}},
\end{equation}
where $\mu(\cdot)$ and $\sigma(\cdot)$ denote the spatial mean and standard deviation. For adjacent feature levels ordered from coarse to fine, the normalized scale-transition descriptor is
\begin{equation}
    \Delta_m^l
    =
    \frac{
    Z_m^{l+1}-\mathcal{U}(Z_m^l)
    }{
    \max\!\left\{
    \operatorname{Mean}\!\left(
    \left|Z_m^{l+1}-\mathcal{U}(Z_m^l)\right|
    \right),\epsilon
    \right\}
    },
    \quad l=1,\ldots,L-1,
\end{equation}
where $\mathcal{U}(\cdot)$ denotes bilinear interpolation to the spatial size of the finer feature map. The denominator normalizes the mean absolute magnitude of the transition response.

The teacher is frozen, and its transition descriptors are treated as fixed targets. The CST loss is defined as
\begin{equation}
    \mathcal{L}_{\mathrm{CST}}
    =
    \frac{1}{L-1}
    \sum_{l=1}^{L-1}
    \operatorname{SmoothL1}_{\beta=0.1}
    \left(
    \Delta_S^l,\operatorname{sg}(\Delta_T^l)
    \right),
\end{equation}
where $\operatorname{sg}(\cdot)$ denotes the stop-gradient operation. In student training, this loss is computed for each input view and averaged across views. It transfers the normalized spatial change between adjacent scales rather than matching the raw feature channels.

\subsection{Same-Scene Multi-Degradation Consistency}

To expose the student to different haze strengths while preserving the same clear target, DCSTD generates auxiliary haze views from $J$. For the $k$-th synthetic view, a stochastic field $D_k(x,y)$ is sampled on a coarse grid, resized to the image resolution using bilinear interpolation, and rescaled to the interval $[0.5,1.0]$. A scattering coefficient $\beta_k$ is sampled from $[0.45,1.45]$. The transmission field is
\begin{equation}
    t_k(x,y)
    =
    \operatorname{clip}\!\left(
    \exp[-\beta_k D_k(x,y)],
    0.22,0.98
    \right).
\end{equation}
The atmospheric light $A_k$ is sampled independently for each color channel from $[0.72,1.0]$. The synthetic hazy observation is generated by the atmospheric-scattering-inspired formulation
\begin{equation}
    I_k^{\mathrm{syn}}(x,y)
    =
    J(x,y)t_k(x,y)
    +
    A_k\left[1-t_k(x,y)\right].
\end{equation}
The training view set is
\begin{equation}
    \mathcal{V}(J)
    =
    \{I_0,I_1^{\mathrm{syn}},\ldots,I_K^{\mathrm{syn}}\},
\end{equation}
where $I_0$ is the original paired hazy observation. The supplied training script uses two synthetic views by default, so each clear scene is represented by the original observation and two generated views. These synthetic views are stochastic augmentation samples; their transmission fields are not calibrated estimates of real scene depth or atmospheric transmission.

For each view $v$, the student produces a transition descriptor $\Delta_{S,v}^{l}$. The mean descriptor for the same scene is computed as
\begin{equation}
    \overline{\Delta}_{S}^{l}
    =
    \operatorname{sg}\!\left(
    \frac{1}{|\mathcal{V}|}
    \sum_{v\in\mathcal{V}}
    \Delta_{S,v}^{l}
    \right).
\end{equation}
The MDSC loss is
\begin{equation}
    \mathcal{L}_{\mathrm{MDSC}}
    =
    \frac{1}{|\mathcal{V}|(L-1)}
    \sum_{v\in\mathcal{V}}
    \sum_{l=1}^{L-1}
    \operatorname{SmoothL1}_{\beta=0.1}
    \left(
    \Delta_{S,v}^{l},
    \overline{\Delta}_{S}^{l}
    \right).
\end{equation}
This objective encourages similar normalized scale-transition responses across different degradation views of the same scene. It does not force the complete feature tensors to be identical across haze levels.

\subsection{Joint Optimization}

For each view, the student restoration is supervised by the shared clear target. The reconstruction loss is
\begin{equation}
    \mathcal{L}_{\mathrm{rec}}
    =
    \frac{1}{|\mathcal{V}|}
    \sum_{v\in\mathcal{V}}
    \left[
    \left\|\hat{J}_v^S-J\right\|_1
    +
    \lambda_s
    \left(1-\operatorname{SSIM}(\hat{J}_v^S,J)\right)
    \right],
\end{equation}
where SSIM measures local structural similarity \cite{wang2004ssim}. The complete student objective is
\begin{equation}
    \mathcal{L}_{\mathrm{total}}
    =
    \mathcal{L}_{\mathrm{rec}}
    +
    \lambda_t\mathcal{L}_{\mathrm{CST}}
    +
    \lambda_c\mathcal{L}_{\mathrm{MDSC}},
\end{equation}
where $\lambda_s$, $\lambda_t$, and $\lambda_c$ control the structural reconstruction, transition distillation, and cross-view consistency terms. The teacher parameters are frozen, and gradients are used to update the student. During inference, only $S_{\theta}$ is retained.

\begin{table}[t]
\caption{Quantitative comparison on DHID and LHID. Higher PSNR and SSIM and lower CIEDE2000 and LPIPS indicate better results.}
\label{tab:comparison}
\centering
\setlength{\tabcolsep}{3pt}
\renewcommand{\arraystretch}{1.15}
\resizebox{\textwidth}{!}{%
\begin{tabular}{|c|c|c|c|c|c|c|c|c|}
\hline
\multicolumn{1}{|c|}{Method} & \multicolumn{4}{c|}{DHID} & \multicolumn{4}{c|}{LHID}\\
\hline
& \shortstack{PSNR (dB)\\$\uparrow$} & \shortstack{SSIM\\$\uparrow$} & \shortstack{CIEDE2000\\$\downarrow$} & \shortstack{LPIPS\\$\downarrow$} & \shortstack{PSNR (dB)\\$\uparrow$} & \shortstack{SSIM\\$\uparrow$} & \shortstack{CIEDE2000\\$\downarrow$} & \shortstack{LPIPS\\$\downarrow$}\\
\hline
BaryIR \cite{baryir2026} & 18.52 & 0.771 & 14.356 & 0.205 & 23.74 & 0.851 & 8.128 & 0.147\\
HPCD \cite{hpcd2026} & 11.65 & 0.608 & 26.114 & 0.415 & 13.41 & 0.664 & 22.582 & 0.318\\
BiLaLoRA \cite{bilalora2026} & 19.84 & 0.798 & 11.528 & 0.218 & 19.48 & 0.761 & 12.395 & 0.224\\
PDDA \cite{pdda2026} & 20.62 & 0.818 & 10.741 & 0.197 & 21.24 & 0.827 & 10.735 & 0.175\\
FreeDehaze \cite{freedehaze2026} & 12.18 & 0.619 & 25.189 & 0.421 & 14.08 & 0.682 & 21.764 & 0.321\\
R2R \cite{r2r2026} & 21.42 & 0.821 & 10.356 & \textbf{0.192} & 24.91 & 0.873 & 6.724 & \textbf{0.143}\\
C$^2$AIR \cite{kulkarni2024c2air} & 18.25 & 0.791 & 14.842 & 0.221 & 20.18 & 0.815 & 11.418 & 0.164\\
CoRUN \cite{fang2024corun} & 22.38 & 0.815 & 8.126 & 0.219 & 22.95 & 0.788 & \textbf{6.483} & 0.182\\
\textbf{DCSTD (Ours)} & \textbf{22.45} & \textbf{0.827} & \textbf{8.105} & 0.202 & \textbf{25.63} & \textbf{0.881} & 6.512 & 0.151\\
\hline
\end{tabular}%
}
\end{table}

\begin{figure}[t]
\centering
\includegraphics[width=0.98\textwidth]{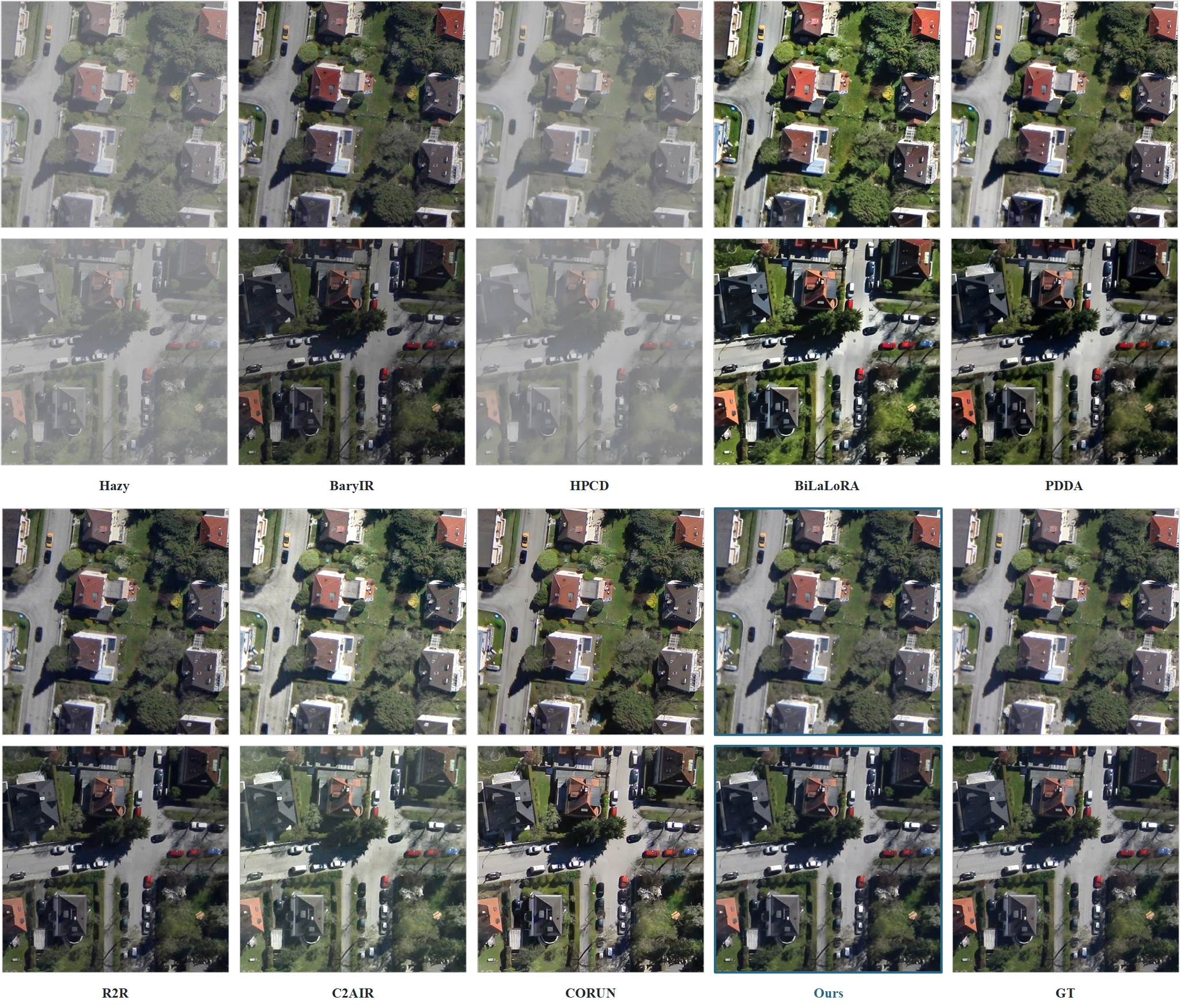}
\caption{Qualitative comparison on the DHID dense-haze test set. From left to right: Hazy, BaryIR, HPCD, BiLaLoRA, PDDA, R2R, C$^2$AIR, CoRUN, DCSTD, and GT.}
\label{fig:dhid_visual}
\end{figure}

\begin{figure}[t]
\centering
\includegraphics[width=0.98\textwidth]{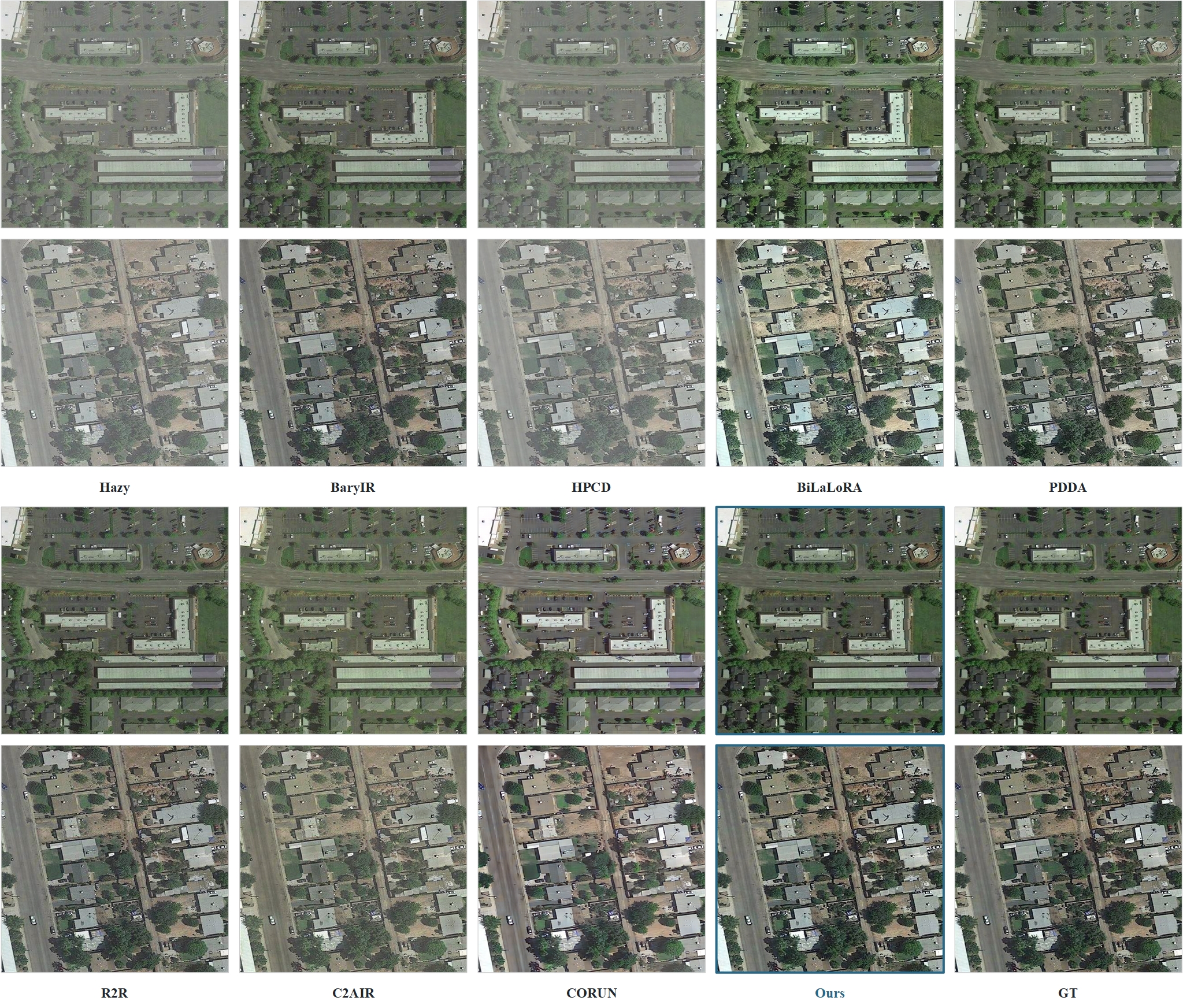}
\caption{Qualitative comparison on the LHID light-haze test set. From left to right: Hazy, BaryIR, HPCD, BiLaLoRA, PDDA, R2R, C$^2$AIR, CoRUN, DCSTD, and GT.}
\label{fig:lhid_visual}
\end{figure}

\section{Experiments}

This section evaluates DCSTD on DHID and LHID. The experiments include quantitative comparisons on both datasets, qualitative comparisons on representative scenes, and a module ablation study on DHID.

\subsection{Experimental Setting}

\textbf{Datasets.} We evaluate the proposed method on two paired remote sensing haze datasets, DHID and LHID, from HRSD \cite{zhang2022dense,dong2024eded}. DHID provides 14,490 hazy training images and 500 test images for evaluating performance under dense haze. LHID includes TestA and TestB, each containing 500 paired images, and is used to assess restoration under light haze and varying degradation levels. The reported evaluations use the designated test images, which are kept separate from student training.

\textbf{Baseline Methods.} We compare DCSTD with eight methods: CoRUN \cite{fang2024corun}, C$^2$AIR \cite{kulkarni2024c2air}, PDDA \cite{pdda2026}, BiLaLoRA \cite{bilalora2026}, FreeDehaze \cite{freedehaze2026}, BaryIR \cite{baryir2026}, HPCD \cite{hpcd2026}, and R2R \cite{r2r2026}. 

\textbf{Evaluation Metrics.} Four full-reference metrics are adopted: peak signal-to-noise ratio (PSNR), structural similarity (SSIM), CIEDE2000, and learned perceptual image patch similarity (LPIPS). PSNR measures pixel-wise reconstruction fidelity \cite{hore2010psnr}, while SSIM evaluates luminance, contrast, and structural similarity \cite{wang2004ssim}. CIEDE2000 measures perceptual color difference in the CIELAB color space \cite{sharma2005ciede2000}, and LPIPS measures deep-feature perceptual distance \cite{zhang2018lpips}. Higher PSNR and SSIM and lower CIEDE2000 and LPIPS indicate better results.

For a reference image $J$ and restored image $\hat{J}$, PSNR is computed as
\begin{equation}
    \operatorname{PSNR}(\hat{J},J)
    =
    10\log_{10}\left(
    \frac{MAX^2}{\operatorname{MSE}(\hat{J},J)}
    \right),
\end{equation}
where $MAX$ denotes the maximum possible pixel value under the adopted image range. CIEDE2000 is averaged over corresponding pixels after conversion to CIELAB.

\textbf{Implementation Details.} Experiments are conducted using PyTorch 2.1.2 and Python 3.10 with CUDA 11.8 on Ubuntu 22.04. The hardware consists of one NVIDIA RTX 4090 GPU with 24 GB memory and an Intel Xeon Platinum 8352V CPU with 16 vCPUs. Input images are converted to RGB, resized to $256\times256$, and normalized to $[0,1]$. Random horizontal and vertical flips are applied during training. A pretrained teacher checkpoint is loaded and frozen during student optimization. The student uses a base channel width of 24 and is trained with AdamW, a batch size of 2, 100 epochs, an initial learning rate of $2\times10^{-4}$, and a weight decay of $10^{-4}$. Cosine annealing is used for learning-rate scheduling. Two synthetic haze views are generated for each clear training image. The loss weights are set to $\lambda_s=0.2$, $\lambda_t=0.1$, and $\lambda_c=0.05$.
\begin{table}[t]
\caption{Ablation study of CST and MDSC on DHID.}
\label{tab:ablation}
\centering
\begin{tabular}{|c|c|c|c|c|}
\hline
Variant & PSNR (dB)$\uparrow$ & SSIM$\uparrow$ & CIEDE2000$\downarrow$ & LPIPS$\downarrow$\\
\hline
Student & 19.42 & 0.734 & 12.865 & 0.241\\
Student + CST & 21.15 & 0.785 & 9.412 & 0.218\\
Student + MDSC & 20.87 & 0.792 & 9.854 & \textbf{0.202}\\
\textbf{Full DCSTD} & \textbf{22.45} & \textbf{0.827} & \textbf{8.105} & \textbf{0.202}\\
\hline
\end{tabular}
\end{table}
\begin{figure}[t]
\centering
\includegraphics[width=0.98\textwidth]{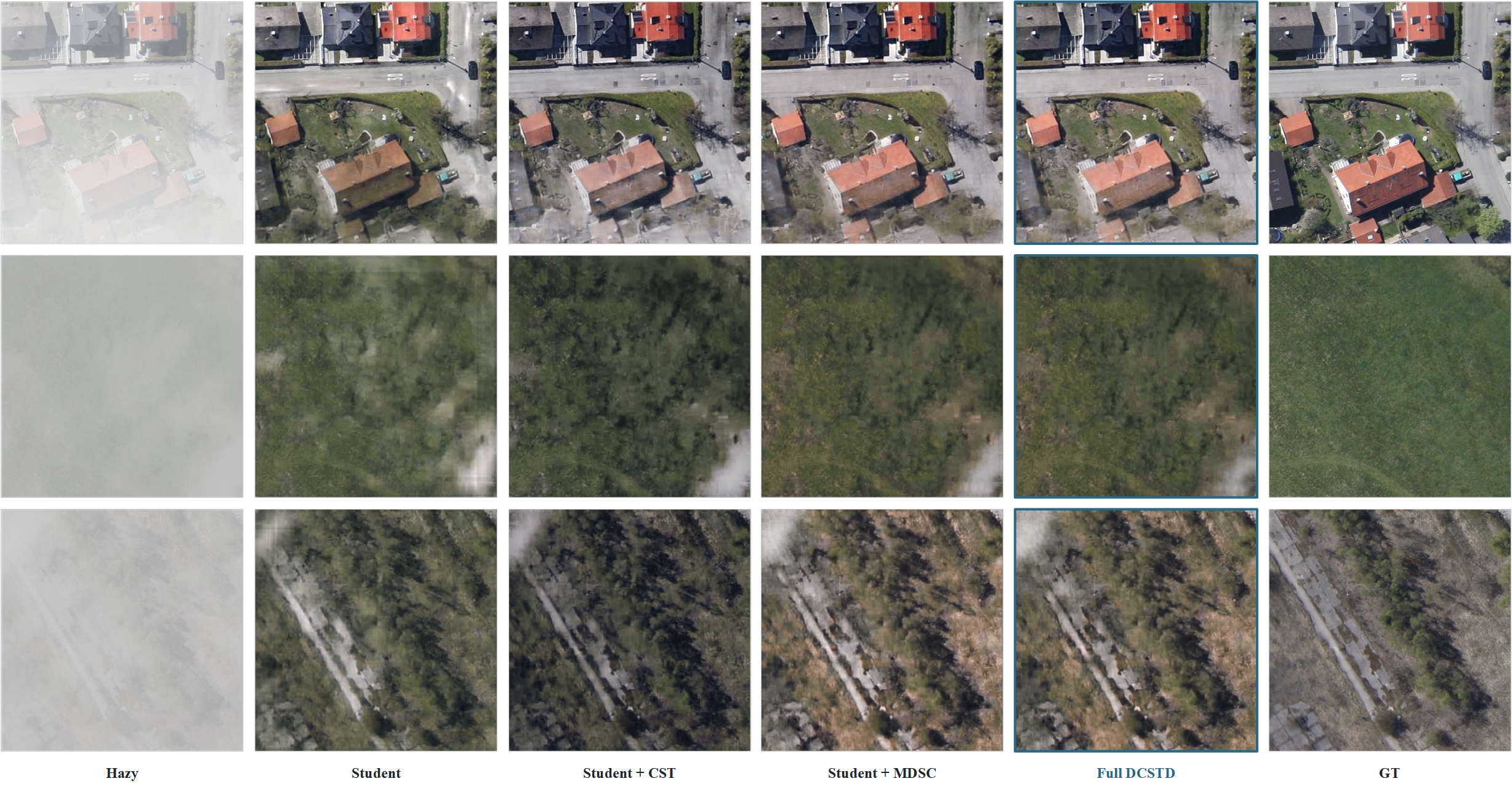}
\caption{Visual ablation comparison on DHID. From left to right: Hazy, Student, Student + CST, Student + MDSC, Full DCSTD, and GT.}
\label{fig:ablation_visual}
\end{figure}

\subsection{Quantitative Comparison}

Table~\ref{tab:comparison} reports the quantitative results on DHID and LHID. On DHID, DCSTD achieves the highest PSNR and SSIM values and the lowest CIEDE2000 value among the compared methods, while R2R achieves a lower LPIPS value. On LHID, DCSTD obtains the highest PSNR and SSIM values. CoRUN achieves the lowest CIEDE2000 value, whereas R2R reports the lowest LPIPS value. These results indicate that DCSTD provides competitive reconstruction fidelity and structural similarity across both haze conditions, although it does not achieve the best performance on every perceptual metric.

\subsection{Qualitative Comparison}

Figures~\ref{fig:dhid_visual} and~\ref{fig:lhid_visual} present representative visual comparisons on DHID and LHID, respectively. The displayed results include the hazy input, seven baseline methods, DCSTD, and the ground truth. The visual comparison focuses on residual haze, color consistency, object boundaries, and local texture recovery. FreeDehaze remains included in the quantitative comparison but is omitted from the visual panels because of figure-layout constraints.

\subsection{Module Ablation}

The module ablation study is conducted on DHID to evaluate the individual and combined effects of CST and MDSC. Four configurations are compared using the same student backbone and evaluation split: the student trained with reconstruction supervision only, the student with CST, the student with MDSC, and the full DCSTD model. Table~\ref{tab:ablation} reports the quantitative results, while Fig.~\ref{fig:ablation_visual} presents the corresponding visual comparisons of all four configurations.

Table~\ref{tab:ablation} shows that adding either CST or MDSC improves the student baseline. CST produces a larger increase in PSNR, while MDSC improves SSIM and LPIPS relative to the baseline. Combining both objectives gives the highest PSNR, SSIM, and lowest CIEDE2000 among the four configurations. The LPIPS value of the full model is 0.202, matching the Student + MDSC configuration.

\section{Conclusion}

This paper presents DCSTD, a teacher--student framework for remote sensing image dehazing. It represents intermediate features using channel-aggregated activation-energy maps and transfers normalized transitions between adjacent feature scales. A same-scene multi-degradation consistency objective further regularizes the student's transition descriptors across the original hazy observation and synthetic views generated from the same clear image. Paired reconstruction supervision provides the direct image-restoration constraint, while the teacher and auxiliary distillation operations are removed at inference.

The experiments on DHID and LHID evaluate the method under dense- and light-haze conditions, and the DHID ablation study examines the contributions of CST and MDSC. The synthetic transmission fields are stochastic augmentation variables rather than calibrated estimates of real scene depth or atmospheric transmission. Future work may investigate more realistic degradation sampling and broader evaluation under explicitly matched input protocols.

\section{Acknowledgements}
This work was supported by the China Postdoctoral Science Foundation (Grant No. 2026MD804606).

%
%
\bibliographystyle{splncs04}
\bibliography{mybibliography}

\end{document}